# Using Decision Trees and Neural Networks to assess risk factors towards mediation of IP-related disputes

Spyridon Spyratos[1]*, Anton Petrov [1], Tamar Aanen[1], Rubén López Smets[1]

[1] European Union Intellectual Property Office (EUIPO), Alicante Spain

* Corresponding author: spyridon.spyratos@euipo.europa.eu, https://orcid.org/0000-0002-1675-9738

European Union Intellectual Property Office: views and opinions set out in this article are strictly personal and should not be attributed to the EUIPO.

# Abstract

The use of alternative dispute resolution (ADR) methods for amicable settlement of disputes related to intellectual property can result in substantial benefits for both Intellectual Property (IP) offices and businesses. Such benefits include speedy conflict resolution, lower cost for businesses, and protection of business relationships, among others. In this study we present an algorithm for assessing the risk of conflict in an ADR process, to help identify which Trademark disputes will require more effort and resources to ensure success in an ADR process. To estimate the risk of conflict of a mediation process, the proposed algorithm analyses factors such as the degree of textual similarity between trademark denominations, image similarity of figurative elements, and similarity of goods and services descriptions. For all three variables, there was a low risk of conflict within a specific range of similarity percentages which indicated that the two trademarks share a degree of similarity yet are not identical. These results suggests that parties might be more oriented to mediation when the outcome of a dispute is uncertain for both parties. Leveraging historical data, the algorithm has shown the potential to identify mediation cases with a low risk of conflict with 81% accuracy and conciliation cases with a low risk of conflict with 93% accuracy. Our study's limitations include the omission of corporate metrics like organizational scale and industry classification, geographic and market context variables, as well as historical behavioural indicators of the disputing parties' , all of which could yield deeper insights into mediation outcomes.

**Keywords:** Alternative Dispute Resolution, Intellectual Property, Trademarks, Decision Trees, Neural Networks, Statistics, Artificial Intelligence

# 1 Introduction

The use of alternative dispute resolution (ADR) methods for amicable settlement of disputes related to intellectual property (IP) provides a series of benefits to the business compared to the traditional litigation process. According to Arfin (1994) the major disadvantages of litigating these disputes can be the (1) prolonged time to resolution, (2) high cost, (3) inflexibility of the results, (4) lack of control over the outcome, (5) poor predictability of the result, (6) negative publicity, and (7) harm to a business relationship. Previous research (Humphreys & Stürmann, 2018b) has explored factors that affect the willingness and motivation of parties to IP-related disputes to be involved in mediation processes, such as their business interests and existing business relationships, their prior experience with mediation, as well as the possible cost saving compared to traditional litigation.

The effectiveness of a dispute settlement process, particularly mediation, is influenced by multiple factors. According to Sander & Rozdeiczer (2006), key determinants include the goals and priorities of the disputing parties, the features of the process that align with these goals, and the ability of the chosen process to overcome impediments to resolution. Mediation is most effective when parties prioritize confidentiality, cost-efficiency, relationship preservation, and control over the outcome. It facilitates creative problem-solving and mutual satisfaction while allowing flexibility in addressing the unique attributes of the case and the parties involved. Additionally, the process's capacity to overcome communication barriers, emotional tension, and psychological hurdles enhances its effectiveness. However, mediation's suitability diminishes in disputes requiring legal precedent, public vindication, or resolution of fundamental principles, emphasizing the importance of tailoring the process to the specific nature of the conflict.

In this paper, we present the results of the early stages of a project, run at the Mediation Centre of the European Union Intellectual Property Office (EUIPO), which studies the factors that influence the success of different ADR methods (mediation and conciliation) in the settlement of disputes related to the registration of EU trademarks (EUTMs). An algorithm was developed to analyse the correlation between case data and settlement outcomes, using statistical methods such as decision trees, XGBoost, and neural networks. It should be noted that, at the current initial stage of development, a basic model was used which considers only a limited number of the variables defined in theory as potential influencers over the outcome of an ADR process related to trademarks disputes, namely the degree of textual similarity between the denominations of the trademarks, the visual similarity between the figurative elements, as well as the similarity of the goods and services descriptions. The project plan envisages at subsequent stages to expand the analysis with more data, allowing to consider additional variables such as use on the market (current and planned), the flexibility of the parties, their previous negotiations, territorial aspirations, financial situation, existence of conflicts elsewhere in Europe and beyond, etc. At its current stage of development and given the fact that any IP dispute is candidate for a mediation process, the algorithm shall be envisaged to assess the risk factors involved in a dispute and based on three variables. It can be best defined as a proof of concept, which evidences interesting correlations between the complexity of an EUTM dispute and the ADR outcome. Nevertheless, the model can already find limited practical application as it can effectively provide parties with an estimation of the risk level of a specific case and indicate whether mediation or conciliation is more suitable for its amicable resolution. Cases rated with low risk by the algorithm, and that are more likely to result in settlement via mediation, could be in advance identified by IP offices and/or businesses, which could then proactively recommend or seek a mediation as an initial strategy. On the other hand, cases rated by the algorithm as high risk could be initially channelled through the conciliation process.

The algorithm was designed and tested with data from ADR procedures initiated in relation to inter partes appeals before the EUIPO Boards of appeal, stemming from oppositions or cancellations involving EUTMs. It does not extend to conflicts involving registered community designs (RCDs). Furthermore, the proposed algorithm considers only earlier trademark rights, which are the main, but not the only type of rights that can be raised in an opposition or cancellation proceedings. An example of other forms of earlier right would include; company names, domain names and other copyrights, which are not taken into consideration in this study. On the other hand, the model is designed to analyse all types of trademark rights, including EUTMs, international registrations (IRs) designating the EU, and national trademark registrations.

## 1.1 ADR at the EUIPO

The EUIPO is responsible, inter alia, for managing the registration of EUTM and RCDs[1] within the European Union, providing protection for intellectual property rights across all Member States. The formal proceedings discussed in this study are governed by Regulation (EU) 2017/1001 on the European Union trade mark (hereinafter the ‘EUTMR’).[2] Since 2011, EUIPO offers to its users mediation services, which are designed to assist in amicably resolving disputes relating to the registration of EUTMs and RCDs (Stürmann, 2013). ADR solutions offer alternatives to adversarial litigation, allowing parties to control the process, focus on business interests rather than strict legal positions, and achieve flexible, cost-effective solutions.

Building on more than 10 years of experience, in November 2023 the EUIPO established a dedicated Mediation Centre, which offers a range of ADR services (Humphreys & Stürmann, 2018a; EUIPO, 2023) . These services are available to all parties involved in inter partes proceedings before the Office at second instance (appeals) and first-instance for cancellation proceedings. In addition, SMEs can request ADR for oppositions and design invalidities – service which will be gradually extended to all users as of 2025.

The Mediation Centre is gradually and consistently growing to offer new services to users. At the present moment, the EUIPO Mediation Centre can provide services in relation to inter partes disputes, for example, in appeals and opposition and cancellation proceedings where the dispute concerns, is based on or is connected to, EUTMs and/or community designs. During mediation, the parties can invoke, include and present other IP rights and interlinked claims to settle their pending disputes at a global scale. For this reason, the ADR services offered by the Mediation Centre are designed to meet the different needs of parties in a wide range of IP disputes. They are governed by the same basic principles: the neutrality and impartiality of the mediators, conciliators, experts and case managers, the confidentiality of the process, and the voluntary participation of the parties among other (EUIPO, 2024). The two primary services are mediation and conciliation:

**Mediation** at the EUIPO is a process designed to help parties involved in a dispute over EUTM or RCD to reach a mutual agreement with the help of a neutral mediator. The mediator facilitates the discussion but does not impose a solution or offer legal advice. The parties voluntarily decide the extent of issues to be mediated, which can encompass other intellectual property rights or related disputes. The outcome of mediation relies entirely on the parties' consent to the terms of settlement.

---

1 Following the adoption EU design legislative reform, and in particular the publication on 18 November 2024 of Regulation (EU) 2024/2822 of the European Parliament and of the Council of 23 October 2024 amending Council Regulation (EC) No 6/2002 on Community designs and repealing Commission Regulation (EC) No 2246/2002, in the future “community designs” will be called “European Union designs” (EUDs) and the Community design courts will be called the EU design courts, to be consistent with the EU trade mark terminology. However, the new rules will start to apply in phases, first from 1 May 2025, whereas the research described herein concerns cases managed under the preceding regime. For this reason, only legacy terminology is used.

2 Regulation (EU) 2017/1001 of the European Parliament and of the Council of 14 June 2017 on the European Union trade mark (OJ L 154, 16.6.2017, p. 1–9).

**Conciliation** at the EUIPO is an ADR technique, similar to mediation, but where the conciliator is always the rapporteur or examiner in the case. They will continue to act in that role of rapporteurs, even if the conciliation does not lead to a settlement between the parties. The conciliator is also more proactive in making proposals for settling the case: most typically restrictions of the respective lists of goods and services. As in mediation, the conciliator is neutral and impartial and has no authority to settle the case: the settlement is consensual and must be agreed by the parties. Therefore, the main distinction of conciliation is the role of the neutral party, who has also authority to take a decision on the dispute in case that an amicable settlement is not reached. By choosing to proceed with a conciliation, parties also agree not to contest the involvement of the conciliator in any pending or future decision-taking activity on that dispute. As will be seen in the discussion below, this has an important effect on settlement success rates.

## 1.2 Suitability analysis

The suitability of a dispute for resolution by mediation or other ADR methods can be assessed by examining both objective factors (tangible, factual, or external elements) and subjective factors (intangible, perceptual, or relational aspects). The objective factors include the nature and complexity of the dispute, stage of the conflict, enforceability risks, existence of coexisting interests, etc. Mediation is suitable for complex or multi-jurisdictional disputes involving overlapping legal or commercial issues, as it allows for a global, flexible resolution. For instance, disputes spanning multiple IP rights, jurisdictions, or third-party interests are often better managed through mediation. Mediation is generally deemed particularly effective if it takes place at the earliest possible stage of a dispute, but it can still prove to be the best solution even when the dispute is already at an advanced stage. Indeed, when the proceedings have already taken a toll on the parties, it is understandable that they may prefer to avoid investing further financial resources, time, and effort (Humphreys & Stürmann, 2018b). Mediation is beneficial where a court or arbitration ruling would face enforcement challenges due to jurisdictional or financial constraints. Mediated agreements, being voluntary, have higher compliance rates. Furthermore, situations where the parties’ business interests or IP rights are already coexisting (e.g., different markets or territories) tend themselves to mediation, as it can facilitate amicable solutions without adversarial outcomes.

On the subjective side, a suitability analysis can consider the willingness of the parties to negotiate, relationship dynamics, emotional and personal aspects, perceived fairness and control, cultural or language sensitivity, etc. Mediation is not about who is right or wrong in a legal dispute but rather about balancing the business interests of the parties – with the aim of moving a dispute, anchored in the past, towards a forward-looking focus on creation of added value for all involved (Stürmann, 2018). The parties' openness to dialogue and compromise is crucial. Mediation thrives on mutual intent to reach a resolution, even if initial distrust exists. Disputes involving ongoing relationships, such as those between business partners, family-owned businesses, or frequent collaborators, benefit from mediation's focus on preserving and improving relationships. Cases involving strong emotions or personal grievances, such as disputes in family businesses or partnerships, may require mediation's capacity to address underlying emotional tensions constructively. Parties who value control over the process and outcome, as well as those who seek a sense of fairness in resolving the dispute, are more inclined to find mediation suitable. Disputes involving cultural or linguistic differences are well-suited for mediation because it allows flexibility in communication methods, potentially incorporating mediators with cultural competence or multilingual skills.

The objective factors provide tangible indicators of the applicability of mediation, whereas the subjective factors, including the parties' attitudes, relationships, and emotional or cultural contexts, reflect the intangible elements that influence the likelihood of mediation's success. Clearly, a full-scale assessment of the suitability of one or another ADR method for a specific case requires a lot of information, which covers not only the legal grounds, but also the goals and priorities of the disputing parties. Most of this information is not immediately available and requires probing into the case and interviewing the parties. Therefore, the baseline principle followed by the EUIPO Mediation Centre is that all inter partes IP disputes are suitable for amicable resolution. Nevertheless, with the gradual buildup of cases it is recognised that for the purposes of efficient management of resources preliminary case analysis is beneficial for both parties and case managers.

Manual evaluation of ADR suitability can be time-consuming, especially when dealing with high volumes of cases. The study described herein is part of a project which aims to find suitable mechanisms for short-tracking the analysis, including by utilising an algorithm that can quickly assess key case characteristics, saving time for disputing parties and professionals. By analysing patterns across multiple cases, algorithms can generate valuable insights into trends and factors influencing mediation success. These insights can help refine mediation processes and develop more effective ADR policies over time. Furthermore, a tool for preliminary risk assessment analysis can democratise access to ADR mechanisms by providing even non-expert users with an initial orientation. This is particularly valuable for parties without legal representation, as the algorithm can act as a guide to suggest mediation before they commit to costly litigation.

Considering the type of data that was immediately available in the ADR database of the Mediation Centre, it was decided that the first phase of the project for developing an ADR suitability assessment tool would focus on analysing objective elements of the case file.

## 1.3 Preliminary considerations

As noted above, the algorithm described herein was designed and tested with data from ADR procedures initiated in relation to inter partes appeals, stemming from oppositions or cancellations involving EUTMs. To understand better the nature and scope of data analysed in this study, the several important terminological clarifications must be made:

An **opposition** is a formal challenge against the registration of a trademark. When someone applies to register a trademark at the EUIPO, it is checked to make sure it meets the required criteria. If it does, the application is published so that anyone who believes the trademark should not be registered may file an opposition within 3 months of the date of publication. Therefore, the opposition involves two parties: (i) an applicant who has filed an EUTM application and (ii) an opponent who opposes the application. This procedure allows the opponent to protect their earlier EUTM or other rights against a new EUTM application. If the opposition is justified, the contested EUTM application will not be registered. If the opposition is rejected, the EUIPO will proceed with the registration of the EUTM.[3]

The **cooling-off period** refers to a designated timeframe of 2 months, extendable to a maximum of 24, following the notice of opposition, during which parties may attempt to amicably resolve their issues without further action from the EUIPO. If an agreement is reached during the 'cooling-off period', the opposition is terminated and neither party will be ordered to pay costs.[4]

The term ‘**cancellation** proceedings’ encompasses two separate procedures – revocation and invalidity. The difference in general is that revocation applies from the date of the request, whereas a declaration of invalidity removes the registration from the EUTM Register with retroactive effect.[5] Unlike in the case of oppositions, the EUTMR does not provide a formal cooling-off period for cancellation proceedings. Nevertheless, parties involved in a cancellation can still request jointly suspension of proceedings to engage in settlement discussions.

An **appeal** refers to the legal process where one party challenges a decision made by the decision-making instances of the EUIPO.[6] The EUIPO Boards of Appeal are responsible for deciding the appeal, which must be filed within 2 months of the date of notification of the relevant first instance decision.[7] The decisions of the Boards are, in turn, liable to actions before the General Court of the European Union. The algorithm described in this study focuses only on appeals that are based on opposition or cancellation proceedings and grounded on likelihood of confusion under Art. 8 (1) EUTMR. The algorithm has not still been tested specifically for disputes related to earlier rights under Art. 8(4) EUTMR,[8] bad faith (Art. 59(1)(b) EUTMR) or actions of recalcitrant agent (Art. 8(3) EUTMR). In order to avoid confusion with those and other appeals resolved by the Boards of Appeal,[9] hereinbelow we use the term ‘inter partes appeals’ in the narrow sense defined in the preceding sentences.

---

[3] For more information see Chapter IV, Section 4 EUTMR.

[4] See Trade mark and Design Guidelines, Part C, Opposition, Section 1, Opposition proceedings, Sub-section 3, Colling-off Period.

[5] For more information see Chapter VI, Sections 2 - 5 EUTMR.

[6] For the sake of completeness, it should be noted that the Boards of Appeal are responsible for deciding on appeals against first instance decisions taken by the EUIPO concerning not only EUTMs, but also RCDs and EU geographical indications for craft and industrial products. However, the last two category of cases were not included in the dataset analysed in this study.

[7] For more information see Chapter VII, EUTMR.

8 Pursuant to Art. 8(4) EUTMR, in addition to the earlier trade marks specified in Art. 8(2) EUTMR, non-registered trade marks and other signs protected at Union or Member State level used in the course of trade of more than mere local significance can be invoked in an opposition provided that such rights confer on their proprietors the right to prohibit the use of a subsequent trade mark.

[9] The Boards of Appeal also hears cases where there is only one party to the appeal, but ADR services are not offered for such cases, and they were not included in the dataset used in this study. For more information on ex parte appeals see Art. 69

# 2 Data

ADR procedures in the context of EUTM disputes can be very complex. Each mediation or conciliation case may encompass a range of inter partes appeals, involving numerous oppositions or cancellations. During 2023, the three main volumes of appeals received by type of proceeding at the Boards of Appeal were those related to decisions on oppositions (52.98%), absolute grounds (18.73%) and cancelations (16.37%). The second category are ex parte cases, which fall outside the scope of the study as they are not susceptible to mediation. Each cancellation and opposition case, analysed in the course of this study, could potentially represent a conflict between an EUTM or an IR and one or more pre-existing rights, such as other EUTMs, IRs designating the EU, or national trademark registrations.[10] In Figure 1 we present the complexity of these cases.

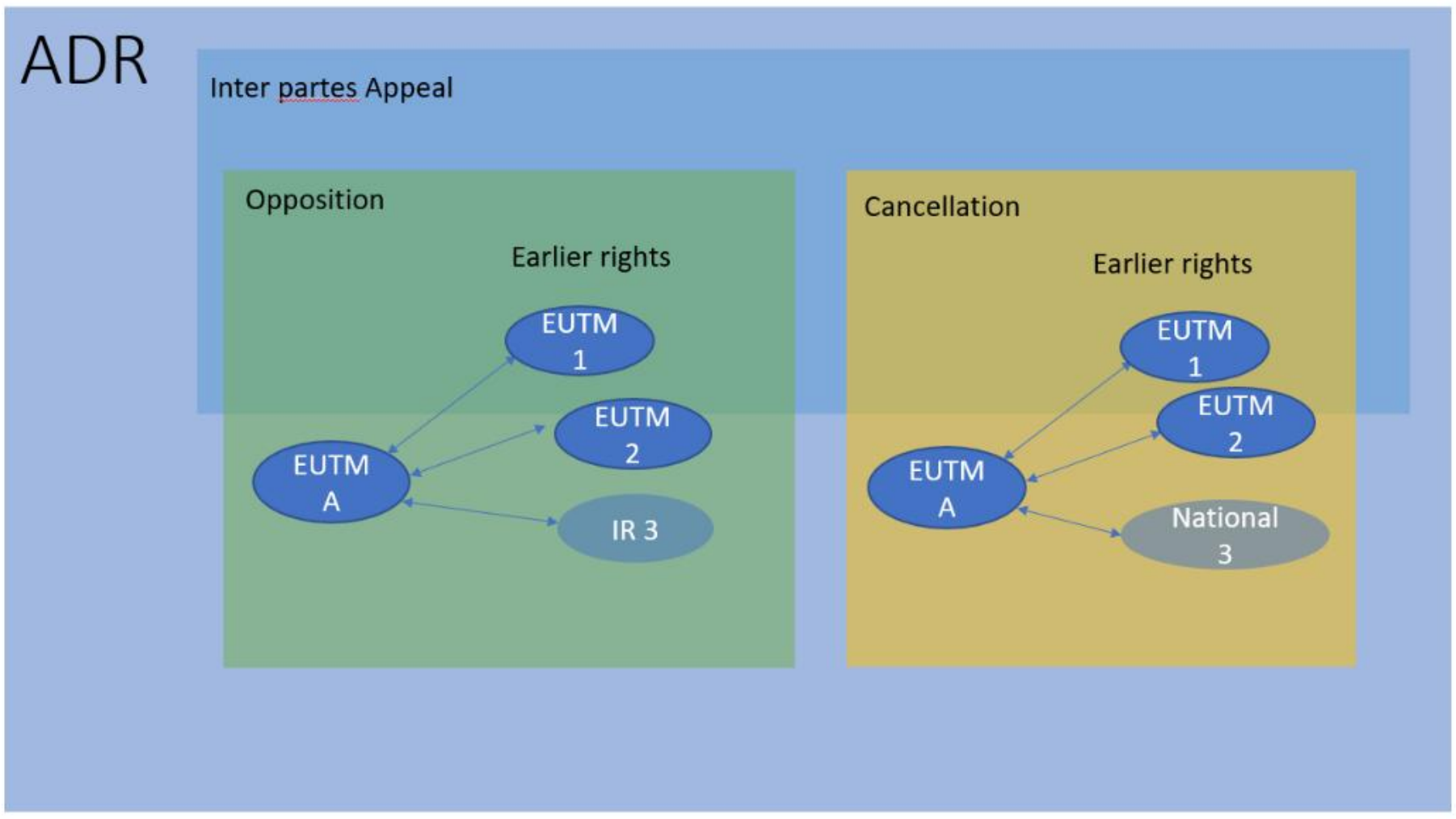

*Figure 1: Landscape of ADR cases on inter-partes Appeals arising from Oppositions or Cancellations*

The ADR dataset used in this study included 512 documented ADR cases on inter partes appeals. We further excluded ADR cases involving multiple inter partes appeals, reducing our dataset to 397 cases. We focused on completed ADR cases with a 'closed' status and a clear outcome (settlement or no settlement), narrowing our dataset to 373 cases. Focusing on inter partes appeals from oppositions or cancellations, as outlined in the Introduction, the algorithm excludes cases originating from design invalidities. This resulted in a dataset limited to 312 ADR cases. Lastly, we limited our analysis to ADR cases involving relative grounds and based on the legal provisions of EUTMR Art. 8(1)(a) and/or EUTMR Art. 8(1)(b), resulting in a final dataset of 182 cases. Of these 182 cases, the conciliation dataset consisted of 74 ADR cases with a total of 172 earlier rights, while the mediation dataset consisted of 108 ADR cases with a total of 315 earlier rights.

The similarity of signs depends on the distinctiveness and dominant character of their components, and on other possible relevant factors defined in the opposition decision. In the comparison of trade marks, the visual, phonetic and conceptual similarity must be assessed by weighing up the coinciding and the differing elements, and by taking into consideration their distinctiveness and dominance and whether and to what degree these elements coin the overall impression produced by the marks. All these considerations will lead to a conclusion on the degree of similarity in each (visual, phonetic, and conceptual) aspect.[11] In the following subsections we present in more detail each similarity metric.

---

EUTMR and the Rules of Procedure of the Boards of Appeal (available at: < https://euipo.europa.eu/tunnel-web/secure/webdav/guest/document_library/contentPdfs/about_euipo/boards_of_appeal/Rules_of_Procedure_en.pdf>).

[10] For completeness, it should be noted again that the initial version of the algorithm did not analyse disputes related to earlier rights under Art. 8(4) EUTMR (non-registered trade marks and other signs protected at Union or Member State level, used in the course of trade of more than mere local significance). Such rights further increase the complexity of EUTM disputes but also provide another reason which may lead the parties to negotiate.

[11] See EUIPO Trade mark and Design Guidelines, Part C, Opposition, Chapter 4, Comparison of signs, Sub-section 3, Similarity between the Signs.

## 2.1 Trademark Verbal Similarity

In this study, trademark verbal similarity refers to the similarities between the names/denominations used in trademarks and signs applied for EUTM registration. When assessing trademark denomination similarity, the algorithm checks whether the names are phonetically or textually identical or similar. This is important in trademark law to determine the ‘likelihood of confusion’[12] between two signs. If the denominations of two trademarks are too similar, it can lead to confusion among consumers about the commercial origin of the goods or services for which the signs are used. Therefore, similarity between signs presents a key consideration in EUTM disputes and, respectively in ADR processes. In this case study, we used the following variables, also presented in Table 1, for assessing the trademark similarity:

- **Phonetic similarity:** Phonetic similarity compares words based on their pronunciation, enabling approximate matching of words with similar pronunciations. Phonetic similarity might differ based on the requested languages. Phonetic similarity is a service developed at EUIPO.
- **Text similarity:** Text similarity refers to the pure text distance which quantifies the degree of similarity between two texts. Text similarity is a service developed at EUIPO.
- **Fuzzy similarity partial ratio:** The fuzzy partial ratio computes the similarity between two strings by using a partial ratio method, which compares subsections of the strings to find the best match. The fuzzy partial ratio was estimated using the Fuzzy Wuzzy library (Cohen, 2024).
- **Fuzzy similarity W ratio:** The fuzzy W ratio is a weighted ratio function that compares two strings using different string similarity measures and applies varying weights based on the specific method (such as partial ratios, token sort ratios, and token set ratios) that provides the best match, offering a more comprehensive and balanced similarity score that considers different aspects of the strings being compared. The fuzzy W ratio was estimated using the Fuzzy Wuzzy library (Cohen, 2024).

| Contested Trademark | Earlier Right | Phonetic similarity | Text similarity | Fuzzy partial ratio | Fuzzy W Ratio |
| --- | --- | --- | --- | --- | --- |
| ADR | ADR process | 67% | 64% | 100% | 90% |
| ADR mediation process | ADR process | 73% | 77% | 73% | 86% |

*Table 1. This table presents a detailed comparison of the four distinct variables that assess the similarity between textual data. The trademarks denominations presented are entirely fictional and are not based on real trademarks or ADR cases at EUIPO.*

## 2.2 Trademark Figurative Similarity

Trademark figurative similarity refers to the degree of similarity between the visual elements of two figurative EUTMs. This similarity metric is only relevant when both EUTMs under analysis are figurative. To estimate the trademark visual similarity, we used the 'Figurative pair similarity' service developed by the EUIPO. This service returns a similarity score which is 100 when two images are identical and 0 when two images are completely dissimilar. An example response of this service is presented in Table 2.

| Contested Trademark | Earlier right | Image similarity score |
| --- | --- | --- |

[12] Defined by CJEU as ‘*the risk that the public might believe that the goods and services in question come from the same undertaking or, as the case may be, from economically linked undertakings’* (Judgement of 29 September 1998, C-39/97, Canon Kabushiki Kaisha v Metro-Goldwyn-Mayer, ECLI:EU:C:1998:442, para. 29).

| | | |
|---|---|---|
| 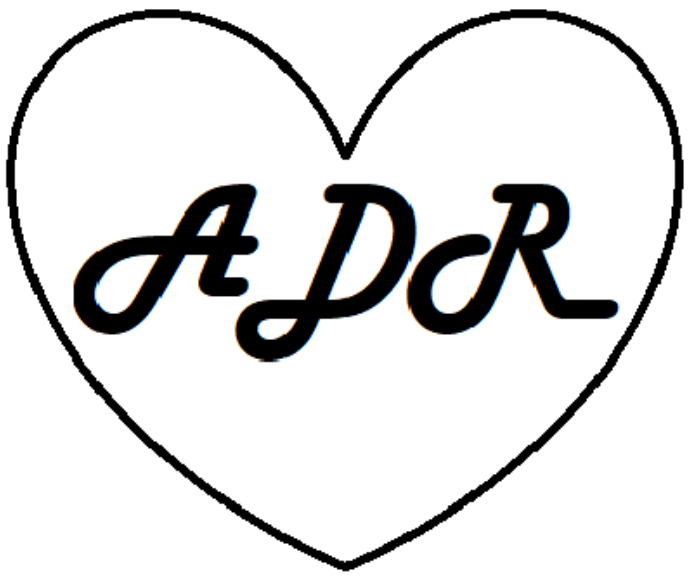  | 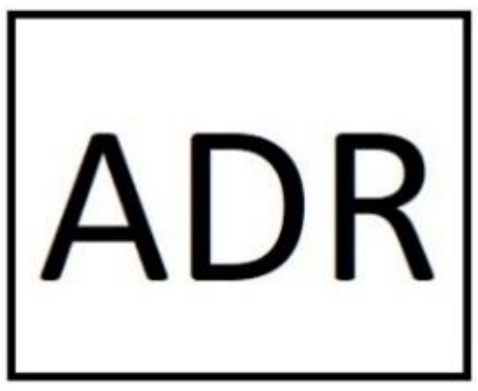  | 87.5% |

*Table 2: Example of Image similarity between two Figurative Trademarks. The trademarks presented are entirely fictional and are not based on real trademarks or ADR cases at EUIPO.*

## 2.3 Good and Services Similarity

The comparison of goods and services is primarily of relevance for the assessment of identity according to Art. 8(1)(a) EUTMR and likelihood of confusion according to Art. 8(1)(b) EUTMR. One of the main conditions for Art. 8(1)(a) EUTMR is the identity of goods/services, while Art. 8(1)(b) EUTMR requires the identity or similarity of goods/services. Consequently, if all goods/services are found to be dissimilar, one of the conditions contained in Art. 8(1) EUTMR is not fulfilled and the opposition must be rejected without addressing the remaining sections of the decision. Equally, the comparison of goods and services is of relevance in invalidity proceedings, since pursuant to Art. 60(1)(a) EUTMR, a registered EUTM is declared invalid where the conditions set out in Art. 8(1) EUTMR are fulfilled. Under EU trademark law, similarity of goods and services should be assessed by considering all the relevant factors relating to those goods and services, including, inter alia, their nature, their intended purpose, their method of use and whether they are in competition with each other or are complementary.[13]

In its first iteration, the algorithm uses a simplified metric, where we estimated the semantic similarity between trademarks based on the descriptions of their goods and services. To this end, we used the sentence-transformers paraphrase-multilingual-mpnet-base-v2 model (Reimers, 2019) a pre-trained, multilingual sentence embedding model, designed for measuring semantic similarity and generating paraphrases across multiple languages. In more detail, we extract goods and services sentences from the trademark data, and we compare all possible combinations of pair comparison as shown in Table 3. We further estimated the maximum, mean and median similarity of all the possible G&S pairs. A limitation to this approach, is that the algorithm estimates the potential conflicts based on the theoretical similarities in goods and services (G&S) descriptions during the registration phase. This comparison may not capture the full complexity of real-world trademark disputes that arise from practical usage in the marketplace. However, these actual usage conflicts, which often surface during the mediation process, cannot be reliably anticipated a priori.

| | Contested Trademark | Earlier right | similarity score | max | mean | median |
|---|---|---|---|---|---|---|
| Full G&S description | Accounting services | Provision of and advising on financial information;<br>Administration of financial affairs;<br>Accountancy services | | 0.98 | 0.76 | 0.67 |
| pair comparison | Accounting services | Provision of and advising on financial information; | 0.64 | | | |
| | Accounting services | Administration of financial affairs | 0.67 | | | |
| | Accounting services | Accountancy services | 0.98 | | | |

[13] C-39/97, Canon, para. 23. See also EUIPO Trade mark and Design Guidelines, Part C, Opposition, Section 2 Double identity and likelihood of confusion, Chapter 2 Comparison of goods and services, 3 Similarity of Goods and services.

*Table 3: Description of the Goods and Services comparison technique*

# 3 Methods

We have developed three methods for assessing risk in an ADR process. These methods are as follows: a) Simple decision trees, described in Section 3.1, which utilize straightforward decision-making logic for prediction; b) A more complex algorithm, XGboost, detailed in Section 3.2, and finally a Neural Network Multiple Instance Learning algorithm, described in Section 3.3. For ADR cases that involve challenges based on multiple earlier rights, the proposed algorithms take all of them into consideration. As shown in Table 4, the algorithm assigns the minimal probability of agreement to the ADR case because one earlier right can significantly complicate the negotiation process. The probability of a possible agreement also reflects the additional effort required by the involved parties and the mediator to reach an agreement.

| Contested Trademark | Earlier right Trademark | phonetic Similarity | Image Similarity | ... | Probability of Agreement | ADR Probability of Agreement |
| --- | --- | --- | --- | --- | --- | --- |
| EUTMXXXX | EUTMXXXW | 100% | 87% | ... | **43%** | **43%** |
| | IR000001 | 80% | N/A | ... | 60% | |
| | NR000101 | 90% | N/A | ... | 70% | |

*Table 4: Description of an ADR case which describes an Opposition when the Contested Trademark is challenged based on multiple earlier rights.*

## 3.1 Decision Tree

The Decision Tree method is a popular statistical algorithm used for classification and regression tasks. Decision trees (Quinlan, 1986) have been widely used in various industries for decades, including the financial sector, due to their simplicity, interpretability, and ability to handle different data types. They work by recursively partitioning the data into subsets based on feature values, creating a tree-like structure. Each internal node represents a decision based on a feature, and each leaf node represents an outcome. This method excels in handling both categorical and numerical data, and performs well even with limited data, as it can capture complex relationships and interactions between features without requiring a large amount of training samples. Finally, ‘it’s easy to interpret and visualize, providing more transparency of its usage. In this paper we used the ‘Decision Tree Classifier’ which is available in the Scikit Learn Python library (Pedregosa, 2011).

To deal with cases with challenges based on multiple earlier rights, the Decision Tree models were trained with all ADR cases with outcome 'Agreement’ including cases with multiple earlier rights. Regarding the cases with ‘No Agreement’ outcome, only cases with single earlier rights were used to train the models. This is because, the Decision Tree algorithm, at its training phase, is not able to distinguish which earlier rights increased the difficulty of a negotiation process leading to ‘No Agreement". Against this limitation, we developed a Multiple Instance Learning model which can deal with ’No Agreement’ cases with multiple earlier rights and is presented in the Section 3.3.

Figure 2, Figure 3, and Figure 4, present a decision tree analysis focusing on different variables: text similarity, goods and services similarity, and image similarity between the contested sign and the earlier rights. Conciliation proves to be a significantly more effective method than mediation for achieving successful dispute resolution based on the analysed ADR dataset. This is why the 'ADR type' variable is the most important variable in the decision trees in Figure 2 and Figure 3. Only in Figure 4, there is no split between mediation and conciliation since the number of observations is very low due to the fact that there are few ADR cases describing conflicts between two figurative trademarks.

In more detail, as shown in Figure 2, there is a highest risk of conflict in both mediation and conciliation when the phonetic similarity between the denomination of the contested and earlier signs is very high, for example above 85%, as well as, when the text similarity is below 60%. This means that the highest probability of ADR success exists when the denominations of the two signs are moderately similar but not identical. Regarding goods and services, the decision tree analysis yielded identical results compared to the text similarity analysis. In more detail, as shown in Figure 3, the lowest risk of conflict during mediation occurs when the maximum goods and services similarity between the G&S descriptions of two trademarks is between 69% and 75%. For conciliation, the results are similar, meaning that the lowest risk of conflict by way of a conciliation exists when the maximum G&S similarity is less than 82%, and the mean G&S similarity is above 26%.Finally, regarding image similarity, as shown in Figure 4, the highest risk of conflict exists when the image similarity is less than 25% or more than 70%. The image similarity results are in line with the text and goods and services similarity, as they also indicate that a higher risk of conflict exists within a specific range of similarity percentages. This consistency across the different analyses highlights the importance of similarity thresholds in determining the likelihood of agreement during mediation and conciliation processes.

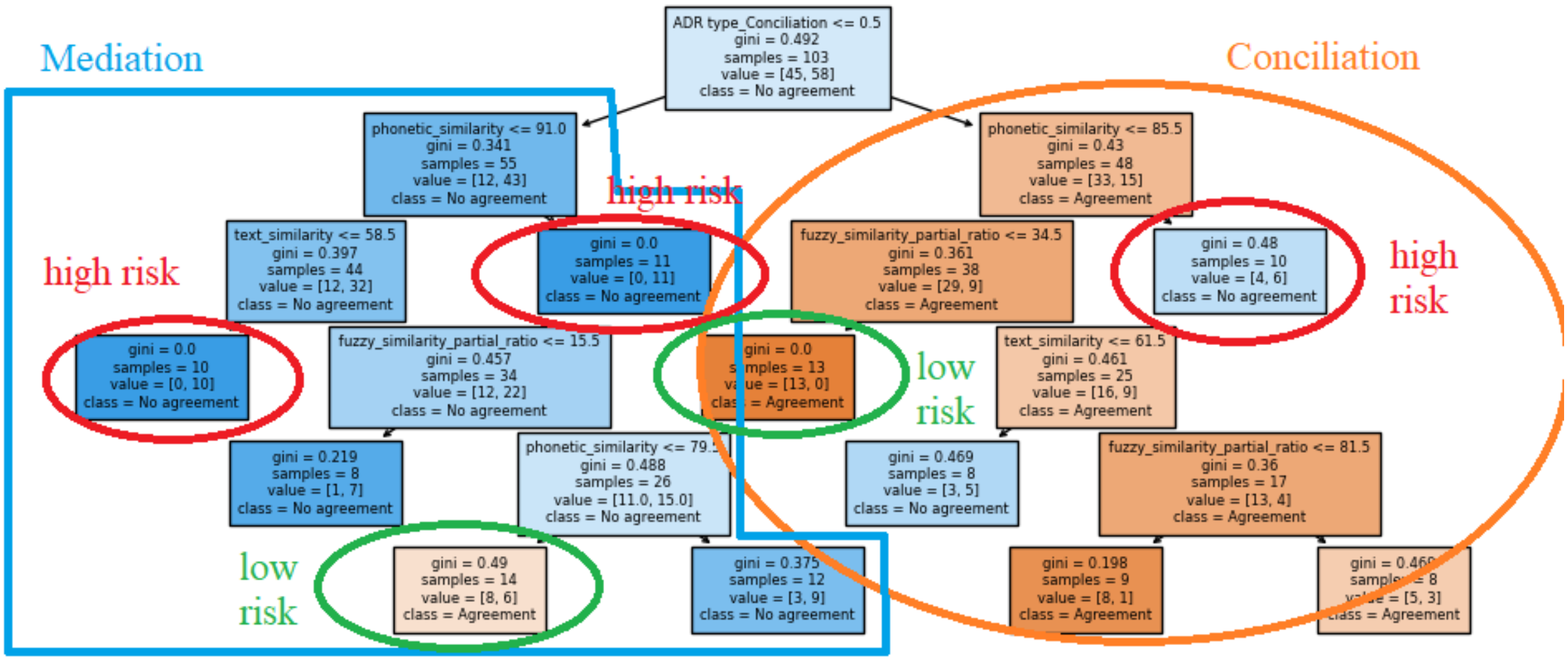

*Figure 2: Decision tree with a limited dataset comprising 103 cases, focusing exclusively on trademark denomination similarity and on the type of the ADR process (mediation or conciliation).*

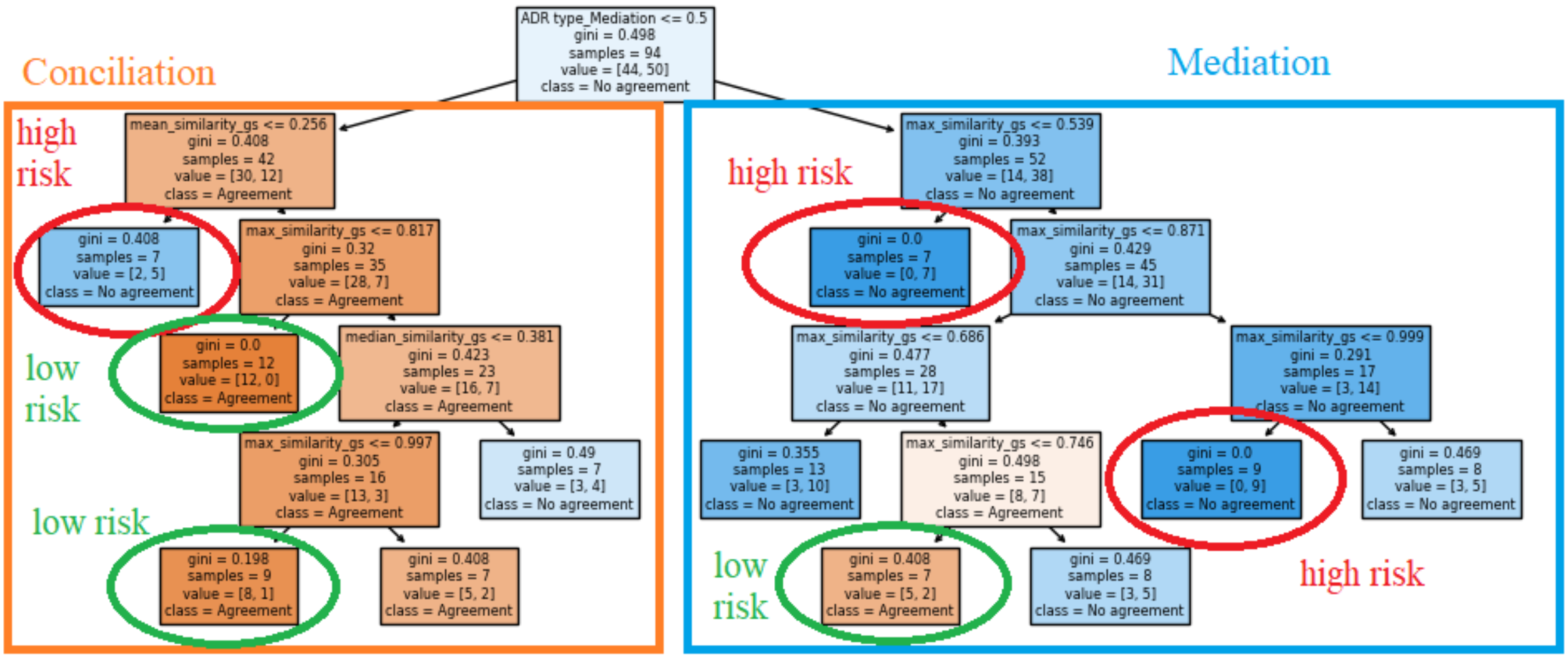

*Figure 3: Decision tree with a limited dataset comprising 94 cases, focusing exclusively on Goods and Services similarity and on the type of the ADR process (mediation or conciliation)*

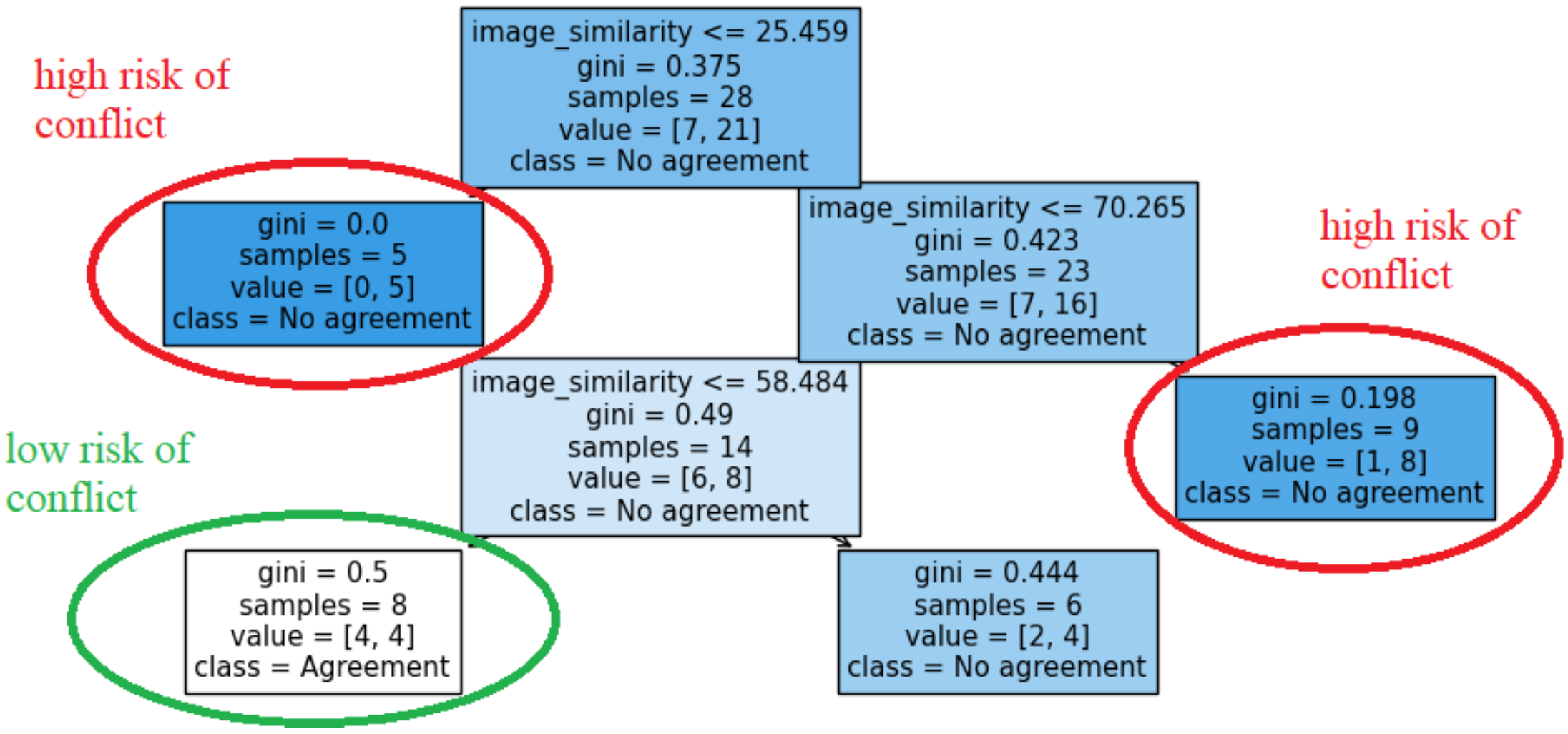

*Figure 4: Decision tree with a limited dataset comprising 28 cases, focusing exclusively on Image similarity.*

## 3.2 XGBoost

XGBoost (eXtreme Gradient Boosting) (Guestrin, 2016) is an efficient and scalable implementation of gradient boosting, a machine learning algorithm used for regression and classification tasks. It leverages an ensemble of decision trees, building them sequentially where each tree attempts to correct the errors of its predecessor. XGBoost introduces several key features such as a novel tree learning algorithm that handles sparse data, a regularized model formalization to prevent overfitting, and an efficient handling of missing data, allowing it to manage features like image similarity scores even when they are missing for non-figurative trademarks. XGBoost has become a popular choice in data science and in practical applications due to its effectiveness in handling a wide range of data types and its robustness to different distributions.

In this study, we used the XGBoost model available in the sklearn library (Pedregosa, 2011). We developed two separate XGBoost models, one for Mediation and one for Conciliation and we present the result of the accuracy assessment in Section 4.2. Similarly to the Decision Tree model, we trained the XGBoost model with all ADR cases with outcome 'Agreement’ including cases with multiple earlier rights. Regarding the cases with ‘No Agreement’ outcome, only cases with single earlier rights were used to train the models. Against this limitation, we developed a Multiple Instance Learning model which can deal with ’No Agreement’ cases with multiple earlier rights and is presented in the next Section.

## 3.3 Multiple Instance Learning - Multi layer perceptron

Multi-instance learning (MIL) (Thomas G. Dietterich, 1997; Amores, 2013) is an advanced machine learning framework particularly beneficial in business applications where data is inherently ambiguous or lacks precise labeling. For the analysis of ADR cases, the MIL framework is particularly useful because, as shown in Figure 1, a contested sign can be challenged by multiple earlier rights. Historical data allows us to know the outcome of an ADR case that has already been closed, but we do not know what the contribution of each individual earlier rights was. It could be that agreement is feasible with some earlier rights, while with others it is not, resulting in an unsuccessful ADR process.

Unlike traditional machine learning methods that operate on single-instance data points, MIL deals with bags of instances, where a label is assigned to a collection of instances rather than individual ones. This approach is particularly useful in scenarios such as customer behaviour analysis where individual data points might not be informative enough on their own. By leveraging the collective information within these bags, MIL models can learn patterns leading to more accurate predictions. In MIL, data is organized into ‘bags’, each containing multiple instances. A bag is labeled as a whole, rather than labeling each individual instance within it. This structure is particularly useful in the context of ADR. Every comparison between an individual earlier right and the contested trademark is an instance in the MIL context, while every ADR case is bag.

One contested sign is often challenged by more than one earlier right. In our dataset the mean number of earlier rights per contested sign is 2.7. To standardize the number of earlier rights by contested sign, to be used by the MIL framework, we used a clustering mechanism to capture those similarities or differences in a fixed number of three "representative" earlier rights. When the number of earlier rights was less than three, we added identical copies of the existing earlier rights to reach the required number of three. The MIL framework was implemented using the Multi-Layer Perceptron (MLP) algorithm of the Scikit learn library (Pedregosa, 2011), which is a type of artificial neural network algorithm. It consists of an input layer, one or more hidden layers, and an output layer. Each layer has multiple interconnected neurons or nodes that process information using activation functions. MLPs learn through a process called backpropagation, adjusting the weights between neurons to minimize the error between predicted and actual outputs, making them suitable for tasks like classification and regression.

# 4 Results

In this section, we detail the accuracy evaluations conducted for the proposed algorithms. Section 4.1 outlines the accuracy assessment for the Decision Tree model, Section 4.2 evaluates the XGBoost algorithm, and Section 4.3 outlines the accuracy assessment of the MIL - MLP algorithm. To assess the predictive performance of these algorithms, we split the ADR dataset into two subsets: a training dataset comprising 70% of the ADR cases and a testing dataset containing the remaining 30%. We conducted six iterations of cross-validation to ensure the robustness of our findings, particularly given the limited size of the training and testing datasets. This process allowed us to evaluate the stability of the predictive accuracy across different data splits. We used two metrics for quantifying the effectiveness of the proposed model, Precision which is described in equation *(1)*, and Recall which is described in equation *(2)* . Precision evaluates the proportion of ADR cases correctly predicted as positive (Agreement) out of all cases predicted to have a positive outcome. Recall measures the percentage of actual positive ADR cases that the model correctly identified. Recall and Precision are estimated as follows:

**Precision** = True Positives / (True Positives + False Positives) (1)

**Recall** = True Positives / (True Positives + False Negatives) (2)

where:

- True Positives (TP) are the correctly identified positive instances (Agreement).
- True Negatives (TN) are the correctly identified negative instances (No agreement).
- False Positives (FP) are the instances that are incorrectly identified as positive (Agreement).
- False Negatives (FN) are the instances that are incorrectly identified as negative (No agreement).

**The baseline success rates** describe the proportion of positive ADR cases (labelled as 'Agreement') in the conciliation or mediation original datasets. These rates serve as a comparison for evaluating model performance. The baseline success rate is estimated using equation (3) as follows:

**Baseline success rate** = Positive ADR cases / All ADR cases (3)

## 4.1 Decision Tree

In Table 5 and Table 6, we present the accuracy assessments of the proposed Decision Tree models. The Conciliation model predicted an 'Agreement' with a 93% precision, a significant increase from the baseline rate of 69% observed in the training dataset. This indicates that the application of the proposed algorithm can help distinguish cases suitable for conciliation. However, it is worth noting that across various random testing iterations, the precision of the testing dataset fluctuated between 81% and 100%. This fluctuation is attributable to the limited size of the training dataset.

For mediation, the results are even more remarkable. The Mediation model predicted an 'Agreement' rate of approximately 81%, enhancing the baseline rate of 20% in the training dataset. This implies that by employing the proposed algorithm, it is possible to distinguish cases where a positive outcome in mediation can be expected.

However, analogue to the Conciliation model, the precision of the testing dataset fluctuated across different random testing iterations, ranging from 50% to 100%. The elevated level of fluctuation in the precision is primarily due to the small size of the training dataset, suggesting a significant degree of uncertainty in the model's predictions. Providing the algorithm with a larger training dataset would decrease this uncertainty.

| **Decision Tree - Conciliation** | | | | | | | |
|---|---|---|---|---|---|---|---|
| *Iteration* | *1* | *2* | *3* | *4* | *5* | *6* | *Mean* |
| Baseline success rate | **69%** | | | | | | |
| Precision | 100% | 93% | 92% | 81% | 100% | 92% | **93%** |
| Recall | 71% | 100% | 79% | 72% | 89% | 75% | **81%** |
| TP | 12 | 13 | 11 | 13 | 16 | 12 | |
| TN | 6 | 9 | 8 | 2 | 5 | 6 | |
| FP | 0 | 1 | 1 | 3 | 0 | 1 | |
| FN | 5 | 0 | 3 | 5 | 2 | 4 | |

*Table 5: Decision Tree Model Accuracy Analysis for ADR Conciliation. This table displays the precision, recall, true positives (TP), true negatives (TN), false positives (FP), and false negatives (FN) across six iterations of cross-validation.*

| **Decision Tree - Mediation** | | | | | | | |
|---|---|---|---|---|---|---|---|
| *Iteration* | *1* | *2* | *3* | *4* | *5* | *6* | *Mean* |
| Baseline success rate | **20%** | | | | | | |
| Precision | 75% | 100% | 86% | 75% | 50% | 100% | **81%** |
| Recall | 43% | 30% | 55% | 43% | 29% | 50% | **42%** |
| TP | 3 | 3 | 6 | 3 | 2 | 4 | |
| TN | 25 | 23 | 21 | 25 | 24 | 25 | |
| FP | 1 | 0 | 1 | 1 | 2 | 0 | |
| FN | 4 | 7 | 5 | 4 | 5 | 4 | |

*Table 6: Decision Tree Model Accuracy Analysis for ADR Mediation. This table displays the precision, recall, true positives (TP), true negatives (TN), false positives (FP), and false negatives (FN) across six iterations of cross-validation.*

In Figure 5 and Figure 6, we present the variable importance of the Decision Tree model. In a decision tree, the more important variables are on the top. For conciliation cases, shown in Figure 5, the most important variables are the ‘max similarity G&S’, followed by the ‘fuzzy similarity W ratio’ and the 'phonetic similarity'. For mediation cases, shown in Figure 6, the most important variables are the ‘phonetic similarity’ followed by the 'fuzzy similarity partial ratio' and the ‘max similarity G&S’. In the below Figures only ADR cases with only one earlier right were taken into consideration.

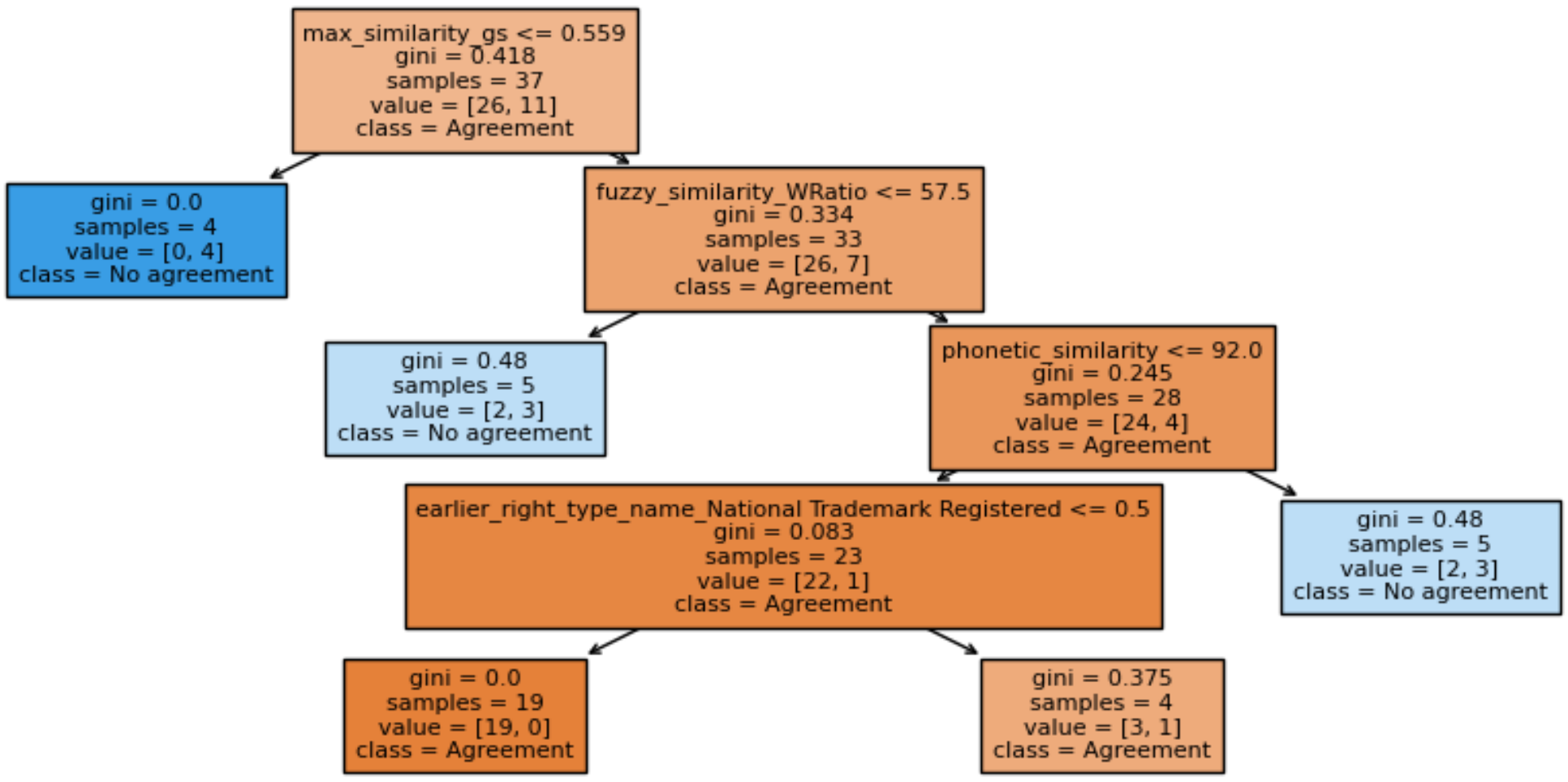

*Figure 5: Variable importance for Conciliation.*

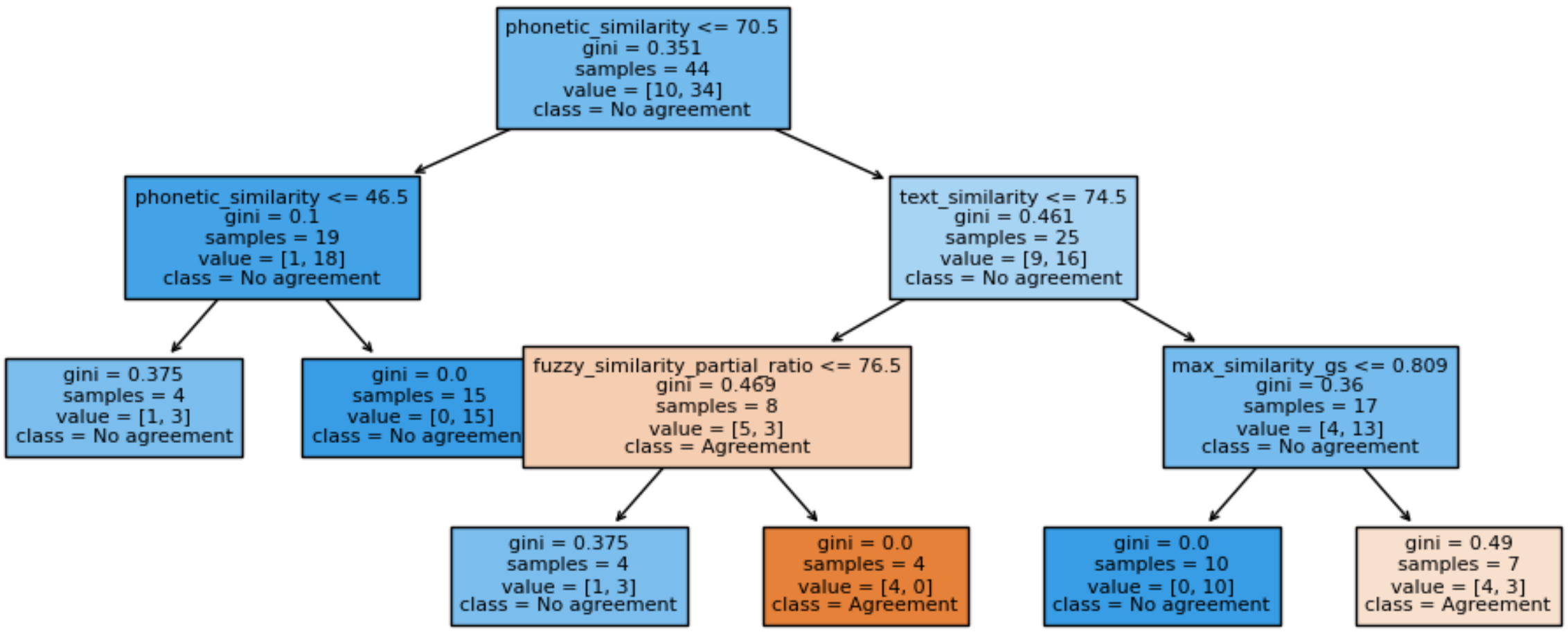

*Figure 6: Variable importance for Mediation.*

## 4.2 XGBoost

In this Section, Table 7 presents the accuracy of the XGBoost algorithm for conciliation cases, and Table 8 details its accuracy for mediation cases. In all iterations, the models performed better than the baseline success rate, which is the current non algorithmic approach for proposing ADR services of the type of mediation or conciliation. The Mean Precision over the 6 iterations for conciliation cases is 77%, which means that the XGBoost algorithm could potentially improve the current success rate by another 8 percentage points. For mediation cases, the mean precision is 40%. This implies that out of every 10 cases in which the current algorithm predicts a high likelihood of a favourable resolution, only 4 are expected to result in a positive outcome, while the remaining 6 are likely to be unsuccessful.

| **XGBoost - Conciliation** | | | | | | | |
| --- | --- | --- | --- | --- | --- | --- | --- |
| *Iteration* | *1* | *2* | *3* | *4* | *5* | *6* | *Mean* |
| Baseline success rate | **69%** | | | | | | |
| Precision | 92% | 69% | 70% | 81% | 72% | 80% | **77%** |
| Recall | 65% | 100% | 100% | 72% | 81% | 50% | **78%** |
| TP | 12 | 13 | 14 | 13 | 13 | 8 | |
| TN | 5 | 4 | 3 | 2 | 2 | 5 | |
| FP | 1 | 6 | 6 | 3 | 5 | 2 | |
| FN | 6 | 0 | 0 | 5 | 3 | 8 | |

*Table 7: XGBoost Model Accuracy Analysis for ADR Conciliation. This table displays the precision, recall, true positives (TP), true negatives (TN), false positives (FP), and false negatives (FN) across six iterations of cross-validation.*

| **XGBoost - Mediation** | | | | | | | |
|---|---|---|---|---|---|---|---|
| *Iteration* | *1* | *2* | *3* | *4* | *5* | *6* | *Mean* |
| Baseline success rate | **20%** | | | | | | |
| Precision | 40% | 66% | 33% | 38% | 23% | 38% | **40%** |
| Recall | 33% | 40% | 18% | 43% | 43% | 38% | **36%** |
| TP | 2 | 4 | 2 | 3 | 3 | 3 | |
| TN | 24 | 21 | 18 | 21 | 16 | 20 | |
| FP | 3 | 2 | 4 | 5 | 10 | 5 | |
| FN | 4 | 6 | 9 | 4 | 4 | 5 | |

*Table 8: XGBoost Model Accuracy Analysis for ADR Mediation. This table displays the precision, recall, true positives (TP), true negatives (TN), false positives (FP), and false negatives (FN) across six iterations of cross-validation.*

In Figure 7 and Figure 8, we present variable importance for both mediation and conciliation cases. The bar charts presented in those Figures depict the relative importance of each variable in the XGBoost model. In line with the Tree model’s variable importance presented in Section 4.1, the most important variable for the conciliation cases is the 'max similarity G&S' and for mediation cases – the 'phonetic similarity'.

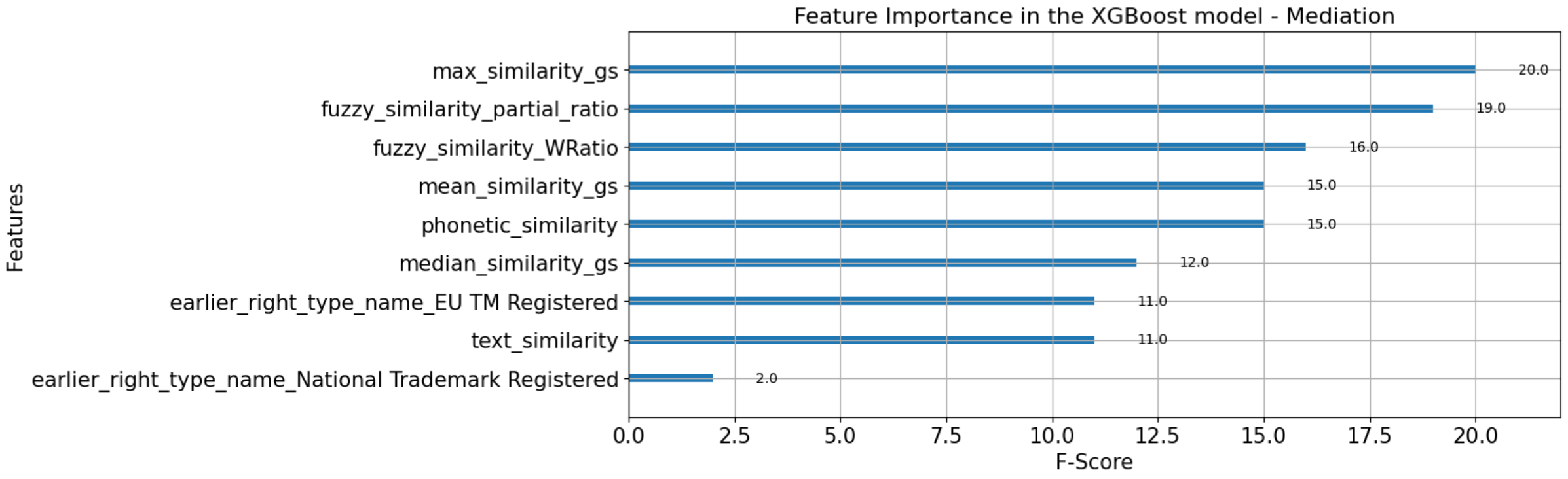

*Figure 7: Variable importance for Conciliation using the XGboost algorithm.*

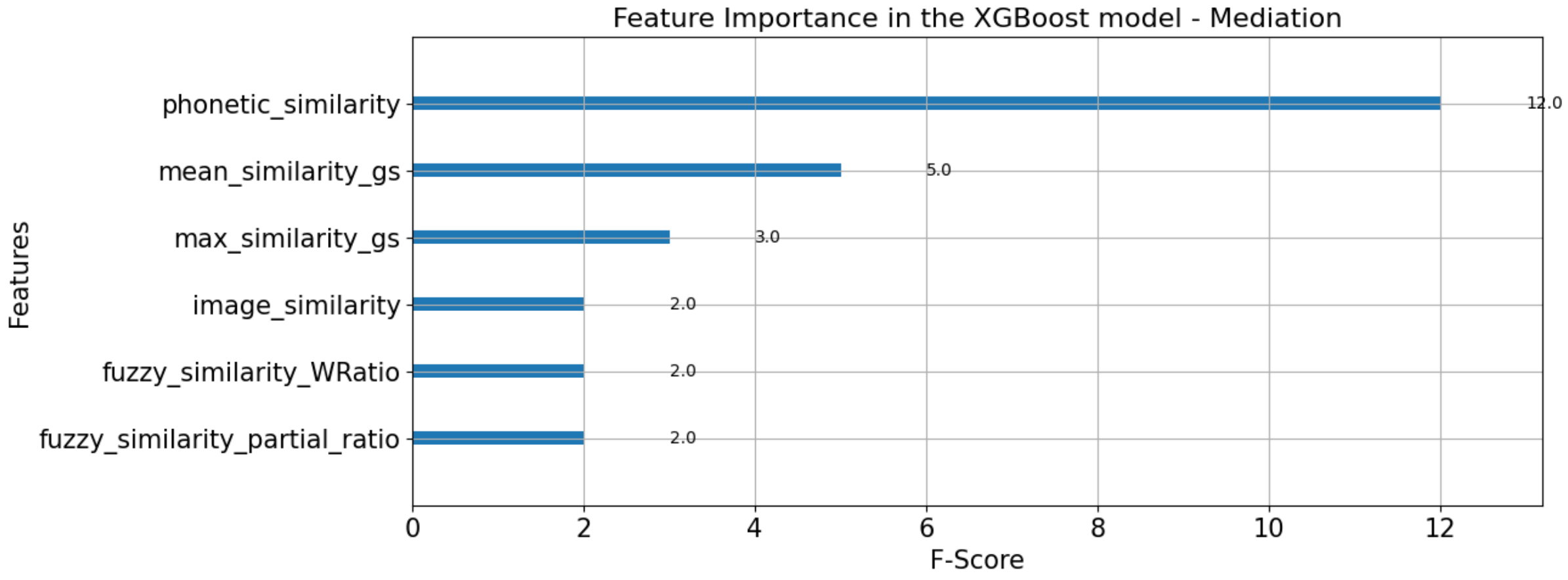

*Figure 8: Variable importance for Mediation using the XGboost algorithm.*

## 4.3 Multiple Instance Learning - Multi layer perceptron

In this section, Table 9 presents the accuracy of the Multiple Instance Learning - Multi layer perceptron algorithm for conciliation cases, and Table 10 details its accuracy for mediation cases. In all iterations, the models perform better than the baseline success rate, which is described in equation (3) . However, the performance was lower than the XGBoost and Decision Tree proposed methods. This is because the MIL-MLP method does not perform well when the volume of available data is low.

| **MIL MLP - Conciliation** | | | | | | | |
| --- | --- | --- | --- | --- | --- | --- | --- |
| *Iteration* | *1* | *2* | *3* | *4* | *5* | *6* | *Mean* |
| Baseline success rate | **69%** | | | | | | |
| Precision | 67% | 67% | 88% | 60% | 69% | 82% | **72%** |
| Recall | 86% | 33% | 37% | 78% | 47% | 41% | **54%** |
| TP | 18 | 8 | 7 | 18 | 9 | 9 | |
| TN | 7 | 9 | 17 | 2 | 14 | 13 | |
| FP | 9 | 4 | 1 | 12 | 4 | 2 | |
| FN | 3 | 16 | 12 | 5 | 10 | 13 | |

*Table 9: MIL MLP Model Accuracy Analysis for ADR Conciliation. This table displays the precision, recall, true positives (TP), true negatives (TN), false positives (FP), and false negatives (FN) across six iterations of cross-validation.*

| **MIL MLP - Mediation** | | | | | | | |
| --- | --- | --- | --- | --- | --- | --- | --- |
| *Iteration* | *1* | *2* | *3* | *4* | *5* | *6* | *Mean* |
| Baseline success rate | **20%** | | | | | | |
| Precision | 22% | 40% | 100% | 10% | 11% | 14% | **31%** |
| Recall | 80% | 29% | 12% | 25% | 100% | 100% | **59%** |
| TP | 4 | 2 | 1 | 1 | 2 | 2 | |
| TN | 12 | 21 | 23 | 18 | 13 | 17 | |
| FP | 14 | 3 | 0 | 9 | 16 | 12 | |
| FN | 1 | 5 | 7 | 3 | 0 | 0 | |

*Table 10: MIL MLP Model Accuracy Analysis for ADR Mediation. This table displays the precision, recall, true positives (TP), true negatives (TN), false positives (FP), and false negatives (FN) across six iterations of cross-validation.*

# 5 Discussion & Conclusions

An automated algorithm for preliminary risk analysis on cases to be proposed for ADR resolution offers numerous benefits by enhancing efficiency, objectivity, and accessibility in dispute resolution. It saves time by rapidly assessing cases, ensures consistent and unbiased evaluations, and lowers costs by reducing reliance on human resources for initial screening. The algorithm can analyze holistically multiple factors, such as case complexity, conflict stage, and confidentiality need, by flagging mediation opportunities early and preventing disputes from escalating. By providing structured guidance, it increases access to justice, particularly for unrepresented parties, and fosters greater adoption of mediation. Additionally, it generates data-driven insights to refine ADR processes, adapt to specific industries, legal systems or scales easily to handle large caseloads, making it a transformative tool for promoting efficient and fair dispute resolution.

The successful outcome of an ADR process depends on the combination of multiple and complex variables, which include both the trademarks involved but also the characteristics of their disputed parties and their representatives. In this study we presented the results of a first stage model, created under a project aiming to develop an algorithm for preliminary analysis of conflict assessment. Due to the limited amount of accessible data, this first iteration of the model focused exclusively on a few objective variables, which include the textual similarity between trademark denominations, image similarity of figurative elements, and similarity of goods and services descriptions. For all three variables, higher probability of agreement exists within a specific range of similarity percentages, which indicated that the two trademarks share a degree of similarity yet are not identical. This suggests that parties might tend to mediate when the outcome of a proceeding (inter partes appeals, oppositions or cancellations) is uncertain for both sides.

Decision trees demonstrated an 81% precision rate in accurately classifying ADR (Alternative Dispute Resolution) cases with a high probability of successful resolution. This assessment is particularly valuable in the context of ADR because it enables practitioners to identify cases with lower chances of a favourable outcome through mediation. Consequently, for these cases, alternative methods such as conciliation can be recommended to facilitate an amicable settlement. Regarding conciliation, the decision tree model was able to identify cases with high probability of successful resolution with a 93% precision. The ability of simple decision trees to handle missing values, such as absent image similarity data, contributes to their effectiveness. For small datasets (such as the ADR dataset used in this study), a single decision tree might be complex enough to capture the underlying patterns. Additional trees (as in the case of XGBoost) might not provide significant benefits and could lead to over-fitting the noise in the dataset rather than generalizing the actual signal. Moreover, the MIL- MLP which is a type of artificial neural network algorithm performed worse than Tree based models such as Decision Trees and the XGBoost algorithm. This finding is in line with the study of (Grinsztajn, 2022), who concluded that Tree based models perform better than Neural Network models when applied to small and medium size tabular dataset of less than 10,000 rows. In different iterations of cross-validation, the results for all the methods used were not very stable, which indicates that the confidence is low, and the real precision rates might be lower. In addition, the limited number of documented ADR cases, which primarily consist of inter partes appeals, may introduce potential algorithmic bias when the system is applied directly to opposition or cancellation cases.

An important limitation of this study is that the utilized variables are limited to the objective characteristics of the trademarks, whereas the probability of settlement of disputes depends to a large extent on the expectations and business interests of the disputants (Macfarlane, 2001; Humphreys & Stürmann, 2018b). According to Sander & Rozdeiczer (2006) the goals of the parties are among the three main categories of factors affecting the effectiveness of a dispute settlement process (together with facilitating features and impediments). Since legal pleadings provide information primarily on the positions of the parties, their actual needs and goals in a dispute require further exploration. Direct input from the parties on these points are normally obtained only in the process of mediation so a preliminary analysis of cases must rely on circumstantial indicators.

Potential advancements in the algorithm in that direction could be the following: First the inclusion of additional corporate metrics, such as organizational scale and industry classification of the disputing parties. To this end, we plan to incorporate ORBIS data, a commercial database that includes a variety of business information on more than 550 million companies across the globe (Moody's, 2024). These variables will contribute to better understanding of how company characteristics relate to mediation outcomes. Second, the inclusion of geographic and market context variables reflecting the actual scope of business activities, by incorporating data on the operational territories, market dynamics, and the jurisdictions of national registrations relevant to the disputing parties. These indicators may provide insights into the goals of the parties, which ultimately affect the outcome of the ADR process. Third, the consideration of other forms of earlier rights, such as company names, unregistered trademark, domain names, copyright, etc. These are often powerful reasons to negotiate since, although purely national, they block registration. Finally, the inclusion of historical and behavioural indicators that describe the willingness of the parties to mediate, business interests, previous negotiations, and the existence of conflicts elsewhere in Europe and beyond. This would involve the collection and analysis of data on prior engagement in mediation and the predisposition towards ADR methods exhibited by the disputing parties.

**In conclusion, the proposed algorithm can assist the selection of suitable cases for mediation and conciliation, thereby potentially increasing settlement success rates.** However, the limited number of documented ADR cases, primarily composed of inter partes appeals, raises concerns about potential algorithmic bias when applied directly to first instance disputes (such as oppositions or cancellations). Despite this, the algorithm consistently delivers similar results across different variables and methodologies which means that the risk of applying the same methodology directly to other dispute resolution proceedings is low. To optimize its performance and adaptability in diverse ADR contexts, it is essential to expand its training and testing datasets by incorporating more ADR cases. By doing so, and by incorporating more variables such as the applicants’ characteristics and scope of business activities, the predictive ability of the algorithm can be significantly further improved.

# 6 Acknowledgements

The authors gratefully acknowledge Eduardo Di Santi for his valuable technical contribution to the development and Python implementation of the Multiple Instance Learning–Multilayer Perceptron (MIL-MLP) algorithm (Section 3.3). The authors also wish to thank their colleagues at the European Union Intellectual Property Office (EUIPO) for their valuable feedback, constructive comments, and helpful suggestions throughout the development of this work.